\documentclass[11pt]{article}
\usepackage[preprint]{acl}
\usepackage{times}
\usepackage[T1]{fontenc}
\usepackage{microtype}
\usepackage{amsmath,amssymb,graphicx,booktabs}
\title{Same Cap, Twice the Tokens:\\
\large When Published Tables Can and Cannot Certify Cost-Matched Rankings}
\newcommand{\affnum}[1]{\textsuperscript{#1}}%
\newcommand{\contact}[1]{\href{mailto:#1}{\textcolor{black}{\textnormal{#1}}}}%
\newcommand{\authorblock}{%
\begin{minipage}{\textwidth}
\centering
\normalfont
{\small\bfseries
 \makebox[\linewidth][s]{Chongyi Wang\affnum{1,*}\hfill Jiarui Zhu\affnum{2,*}\hfill Jianing Liang\affnum{3}\hfill Jiacheng Qv\affnum{3}\hfill Xiaoting Ye\affnum{4}\hfill Jianshan Yang\affnum{5,6,$\dagger$}\hfill Yipeng Yu\affnum{7,$\dagger$}}\par}
\vspace{3pt}
{\fontsize{9}{10.6}\selectfont
 \affnum{1}Shanghai University\hspace{1.2em}\affnum{2}Guangzhou Institutes of Biomedicine and Health, Chinese Academy of Sciences\\
 \affnum{3}Fudan University\qquad\affnum{4}Sanda University\\
 \affnum{5}School of Mechanical Engineering, Zhejiang University of Water Resources and Electric Power, Hangzhou 310018, China\\
 \affnum{6}Zhejiang Engineering Research Center of Advanced Water Conservancy Equipment,\\
 Zhejiang University of Water Resources and Electric Power, Hangzhou 310018, China\\
 \affnum{7}Taobao \& Tmall Group of Alibaba\par}
\vspace{3pt}
{\fontsize{9}{10.6}\selectfont
 \affnum{*}Equal contribution.\quad
 \affnum{$\dagger$}Corresponding authors: Jianshan Yang (\contact{yangjsh@zuwe.edu.cn}) and Yipeng Yu (\contact{yypzju@163.com}).\par}
\end{minipage}%
}
\author{\authorblock}
\hypersetup{
  pdftitle={Same Cap, Twice the Tokens: When Published Tables Can and Cannot Certify Cost-Matched Rankings},
  pdfauthor={Chongyi Wang, Jiarui Zhu, Jianing Liang, Jiacheng Qv, Xiaoting Ye, Jianshan Yang, Yipeng Yu}
}
\begin{document}
\maketitle
\clubpenalty=10000
\widowpenalty=10000
\begin{abstract}
One leaderboard row can crown a winner and prove it loses at equal mean token cost. On held-out math problems, a forced-answering Qwen3.5-4B checkpoint beats its loss-masked counterpart by 8 points at 32K using over twice as many tokens. At equal cost, even its best question-independent cap mixture loses by 26 points. Early finishes leave tokens unused, so reported mean lengths bound accuracy at unreported caps. One row certifies this reversal and two certify the GPT-OSS-20B High--Low reversal. Under common-prefix replay, published tables certify 17 of 18 reversals across three families. Yet for \mbox{Phi-4}, we construct two samples differing only in which late answers are correct. They agree on all lengths, stop flags and scores at 32K and every affordable fixed cap but yield opposite winners under randomized caps. Two counts per length recover full cost and accuracy curves without reasoning text (6~KB for Qwen).
\end{abstract}

\section{Introduction}

Two \mbox{Qwen3.5-4B} checkpoints trade places twice on the same 93 held-out math problems. When a response reaches the training limit, forced answering (F) elicits and scores a final answer, while loss masking (M) excludes the response from the policy loss \citep{zavidnyi2026budget}. Across 372 attempts per checkpoint, F trails M by 100 correct answers at 16K but leads by 30 at 32K. F spends an extra \mbox{4.64 million tokens} at 32K, more than the \mbox{4.07 million} M spends in total. At M's mean budget of 10,932 tokens, F can mix high and low caps and even skip requests. Its best question-independent mixture still trails M by 26 points.

\begin{figure*}[t]
\centering
\includegraphics[width=\linewidth,trim={0 8bp 0 0},clip]{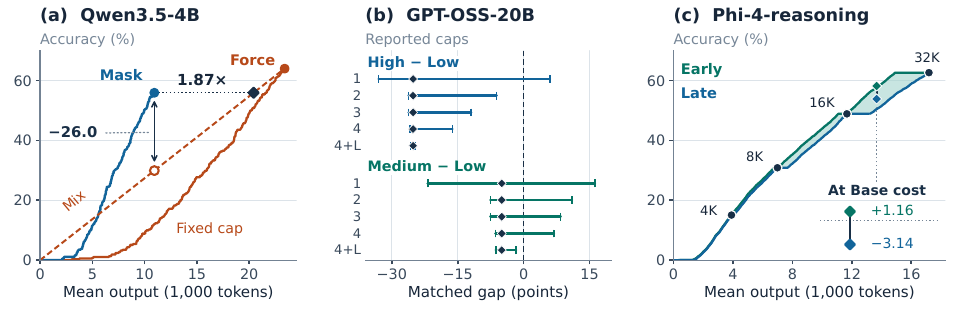}
\caption{(a) F trails M by 26 points at M's cost and ties at $1.87\times$ that cost. (b) Bounds (bars) and replay gaps (diamonds) at Low's cost. 4+L adds lengths and stop flags. (c) Early and late successes preserve four scores and all lengths yet yield opposite winners at Base's cost.}
\label{fig:three}
\end{figure*}

We measured this gap by replaying every cap, yet a reader can prove the reversal from the 32K row alone. One affordable mixture can establish a win, but proving a loss requires an upper bound on every combination of reported and unreported caps. Every answer that finishes correctly by 8K leaves at least 24K tokens unused at 32K, so the gap between 32K and the reported mean length limits the fraction of early successes. We apply this constraint across caps to bound the accuracy of any mixture. A table \emph{certifies} a reversal if the hard-cap winner loses at equal cost on every sample consistent with its rows.

\smallskip\noindent\textbf{RQ1. Can a table certify a reversal?}\\
\emph{Takeaway 1.} \textbf{One row at 32K certifies the Qwen reversal on our held-out set.} On the three largest caps, Theorem~1 certifies 13 of 18 reversals across three families under common-prefix replay, up from eight with the completion constraint alone.

\smallskip\noindent\textbf{RQ2. Do exact lengths suffice?}\\
\emph{Takeaway 2.} \textbf{Even 21,140 rows and all response lengths can leave the winner unknown.} Our two \mbox{Phi-4} constructions agree on all reported scores, lengths and stop flags, yet yield opposite winners. Six rows settle the ranking because they include a decisive cap the larger table omits (Theorem~2).

\smallskip\noindent\textbf{RQ3. What must authors publish?}\\
\emph{Takeaway 3.} \textbf{Publish two counts per length.} At fixed sample size, the counts of attempts and successes at each length determine both curves and vice versa (\mbox{Proposition~3}).

\section{Related Work}

Raising the generation cap can reverse model rankings \citep{desouza2026who}. Fixed-budget training can improve accuracy near the training cap while limiting gains beyond it \citep{zavidnyi2026budget}. CRATER estimates cost and accuracy from individual completion times and outcomes \citep{jiang2026right}, while OTBench compares stopping policies by eliciting answers at intermediate steps \citep{otbench}.

Routing studies trace cost--accuracy frontiers by mixing evaluated policies \citep{routerbench,wang2026dynamic,scout}. Mixing 8K and 32K gives a lower bound. From the same scores and mean lengths we bound all mixtures from above, even those using an unreported 16K cap. ReproEvalCard identifies the artifacts needed to rerun an evaluation \citep{pattnayak-bhatia-2026-reproevalcard}. We prove that counts of attempts and successes by length recover cost and accuracy at every natural cap without new decoding.

\section{Problem setup}
\label{sec:target}

At the largest cap $H$, let $L$ be the observed output length and $Y$ indicate a correct, naturally completed answer. A \emph{natural cap} $b$ truncates the same output after $b$ tokens, with timeouts scoring zero. For integer $0\le b\le H$ (1K is 1,024 tokens), mean cost and accuracy over all attempts are
\begin{equation}
\label{eq:curves}
\begin{aligned}
 C(b)&=\mathbb{E}\min(L,b),\\
 A(b)&=\Pr(Y=1,L\le b).
\end{aligned}
\end{equation}

At $H$, the reference (e.g., M) scores $a$ at mean cost $B$. An \emph{oracle} fits one cap distribution $p$ to all outcomes of the challenger (e.g., F), allowing skips ($b=0$) at zero cost and credit. Each draw from $p$ is independent of the question and decoding randomness. The best attainable gap is
\begin{equation}
\label{eq:gap}
 G(B)=\max_{p:\,\mathbb{E}_p C(b)\le B}\mathbb{E}_p A(b)-a.
\end{equation}
Each mixture is a convex combination of points $(C(b),A(b))$, so two caps suffice on the upper hull (Figure~\ref{fig:three}a). If $G(B)<0$, every affordable mixture loses.

\section{RQ1\texorpdfstring{\enspace}{ }Can a table certify a reversal?}
\label{sec:results}

On 93 held-out problems (P1), F scores 63.98\% at 32K using 23,395 tokens on average, versus 55.91\% for M using 10,932. From these four numbers, Eq.~\eqref{eq:one-row} limits F to 49.95\% on M's budget. By cap $c$, responses have saved $c-C(c)$ tokens on average. Every response that finished correctly by $c$ also leaves all $H-c$ later tokens unused. With $Q=A(H)$, this gives
\begin{align*}
 H-C(H)&\ge c-C(c)+(H-c)A(c)\\
 &\ge H A(c)-Q C(c).
\end{align*}
The second inequality uses $C(c)\le c$ and $A(c)\le Q$. Averaging over $p$ with $\mathbb E_p C(c)\le B$ gives the one-row bound
\begin{equation}
\label{eq:one-row}
 \boxed{G(B)\le \min\Bigl\{Q,1-\frac{C(H)-QB}{H}\Bigr\}-a.}
\end{equation}

\begin{table*}[t]
\centering\small
\setlength{\tabcolsep}{1.9pt}
\renewcommand{\arraystretch}{1.11}
\begin{tabular*}{\linewidth}{@{\extracolsep{\fill}}lrrrrrr@{\hspace{8.5pt}}r@{\hspace{7pt}}r@{}}
\toprule
& \multicolumn{1}{c}{Shared} & \multicolumn{4}{c}{Upper bound by number of caps} & \multicolumn{1}{c}{Sharp range} & \multicolumn{2}{c}{Full replay} \\
\cmidrule(lr){3-6}\cmidrule(lr){8-9}
Pair & 32K & One & Two & Three & Four & 4 caps + lengths & Gap & Paired 95\% CI \\
\midrule
Qwen F $-$ M, P0 & $+10.42$ & $-2.94^{\dagger}$ & $-7.87$ & $-18.14$ & $-18.69$ & $[-25.74,-24.72]$ & $-25.60$ & $[-32.45,-18.22]$ \\
Qwen F $-$ M, P1 & $+8.06$ & $-5.97^{\dagger}$ & $-10.89$ & $-19.98$ & $-20.17$ & $[-26.00,-25.08]$ & $-26.00$ & $[-31.93,-19.78]$ \\
Qwen F $-$ M, P2 & $+11.67$ & $+11.67$ & $+11.67$ & $-10.56^{\dagger}$ & $-11.16$ & $[-16.49,-13.68]$ & $-16.37$ & $[-21.44,-11.15]$ \\
\addlinespace
GPT-OSS High $-$ Low & $+13.50$ & $+5.95$ & $-6.15^{\dagger}$ & $-11.97$ & $-16.20$ & $[-25.76,-24.75]$ & $-25.14$ & $[-30.72,-19.21]$ \\
\phantom{GPT-OSS }High $-$ Med. & $-2.69$ & $-2.69$ & $-2.69$ & $-6.45$ & $-6.46$ & $[-19.07,-17.58]$ & $-18.86$ & $[-24.44,-13.48]$ \\
\phantom{GPT-OSS }Med. $-$ Low & $+16.19$ & $+16.19$ & $+10.97$ & $+8.42$ & $+6.88$ & $[-6.34,-1.73]^{\dagger}$ & $-4.98$ & $[-11.46,+0.72]$ \\
Phi-4 Plus $-$ Base & $+5.63$ & $+5.63$ & $+5.63$ & $+5.63$ & $+5.63$ & $\underline{[-3.14,+1.16]}$ & $-1.37$ & $[-4.43,+1.20]$ \\
\bottomrule
\end{tabular*}
\caption{Accuracy gaps in percentage points (first minus second) at 32K and at the second system's mean cost. We add 8K, 16K and 4K in order. Daggers mark the first reversal certificate. Underlined bounds admit either winner. Sharp ranges use stop flags. Replay intervals resample paired problems.}
\label{tab:main}
\end{table*}

Two points bound all 24,575 caps between 8K and 32K. For adjacent caps $\ell<r$ on the grid augmented with zero, set $D=r-\ell$ and $q=A(r)-A(\ell)$. Responses still running past $\ell$ used every token since the preceding cap $p_0$ and have yet to score. Their fraction is at most
\begin{equation}
\label{eq:survival}
 U=\min\!\left\{1-A(\ell),\frac{C(\ell)-C(p_0)}{\ell-p_0}\right\}
\end{equation}
with $U=1$ at the origin.

\emph{Theorem 1 (two points per interval).}
By Eq.~\eqref{eq:survival}, mean cost rises by at most $DU$. Let $\Delta=DU-[C(r)-C(\ell)]$ be the slack and $s=\min(q,\Delta/D)$. For each $(\ell,r]$ use the points
\begin{equation}
\label{eq:corners}
\begin{aligned}
 &\big(C(\ell),\,A(\ell)+s\big),\\
 &\big(C(\ell)+DU(1-s/q),\,A(r)\big).
\end{aligned}
\end{equation}
Keep only the first if $q=0$. At any budget, optimizing over these points and skips bounds the accuracy of every cap mixture from above.

In Eq.~\eqref{eq:corners}, the first point grants $s$ at no extra cost and the second grants the full gain $q$. If a cap $c\in(\ell,r]$ yields $d=A(c)-A(\ell)>s$, those successes use at least $(r-c)d$ of slack and at most $U-d$ of all attempts continue past $c$. Hence
\[
 DU(d-s)\le q[C(c)-C(\ell)].
\]
The segment thus matches or beats every hidden cap at no greater cost (Appendix~\ref{app:proof}, Figure~\ref{fig:chord}). A feasible score above $a$ certifies a win and an upper bound below $a$ certifies a loss.

We evaluated two pairs of step-300 Qwen3.5-4B checkpoints \citep{zavidnyi2026budget}. For the 8K-trained pair, we fixed the replay test on P0 (120 problems, two draws each) before testing P1 (93 new MathArena problems, four draws each) \citep{balunovic2025matharena}. P2 evaluates the 4K-trained pair on P0 with four draws per problem. All three paired 95\% intervals favor F at 32K (Appendix~\ref{app:paired}, Table~\ref{tab:paired}) and M at equal cost (Table~\ref{tab:main}). On P2, pairing 32K with 16K instead of 8K lowers the gap ceiling from $+11.67$ to $-4.72$ points.

On P1, the 8K row (3.49\% at 8,128 mean tokens) lowers F's ceiling from 49.95\% to 45.03\%. In replay, F scores 12.10\% at its best affordable fixed cap. Its optimal mixture assigns 32,720 tokens to 46.76\% of requests and skips the rest, scoring 29.91\% against M's 55.91\% (Figure~\ref{fig:three}a). Adding F's training-time answer cue and 120-token window as an option raises its optimum only to 32.61\%, still 23.31 points behind M. Even then, F needs $1.85\times$ M's cost to tie (Appendix~\ref{app:window}).

\begin{table*}[t]
\centering\small
\setlength{\tabcolsep}{2pt}
\renewcommand{\arraystretch}{1.14}
\begin{tabular*}{\textwidth}{@{\extracolsep{\fill}}clll@{}}
\toprule
Level & What the authors release & What readers can recover & Example on these records \\
\midrule
1 & Score and mean length at $H$ & One-row ceiling & Qwen F on P1 cannot exceed 49.95\% \\
2 & The same at several caps & Bounds on every cap mixture & GPT-OSS High loses to Low \\
3 & Rows plus lengths and stop flags & Sharp range of possible gaps & Medium trails Low. Phi stays open. \\
4 & Total and correct counts per length & Every cap, mixture and tie cost & Phi Plus trails Base by 1.37 points \\
\bottomrule
\end{tabular*}
\caption{Four ways to report the same attempts. At level 4, counting successes by length recovers every natural-cap score. Since timeouts score zero, the two counts suffice for replay without stop flags or response text.}
\label{tab:release}
\end{table*}

For 48,000 Scorio Trace records \citep{scorio,scoriotrace}, we fixed four comparisons across five settings and computed their bounds before full replay. Matching cost cuts the costlier setting's score by 7.00--38.64 points. GPT-OSS High beats Low on all four exams at 32K and loses on all four at equal cost, even with a separate optimal mixture per exam (Appendix~\ref{app:external}). Pooled across exams, High leads by 13.50 points using 17,868 tokens to Low's 4,222, yet trails by 25.14 points at Low's cost.

The 32K row alone permits either winner. We construct a second High sample with the same 171,529,439 tokens, 5,843 successes and 3,130 timeouts. Placing 4,800 successes at 3,200 tokens and the other finishes near 32,100 gives High 50\% at cap 3,200, beating Low by 2.64 points (Appendix~\ref{app:proof}). High's 8K row (33.56\% at 6,681 mean tokens) rules this out and lowers the gap ceiling from $+5.95$ to $-6.15$ points (Figure~\ref{fig:three}b). Adding 16K then 4K narrows the mean bound width across pairs from 16.87 to 12.92 to 11.10 points. Three rows certify Medium's lead over Low on both AIME exams.

We audited 18 published comparisons of base and trained models across Qwen, Gemma and Nemotron \citep{zavidnyi2026budget}, allowing for rounding. The constraints hold exactly under common-prefix replay and for population curves under cap-blind decoding. With the three largest caps, monotonicity certifies 6 reversals and the completion constraint certifies 8. Theorem~1 certifies 13, adding two for Gemma and three for Nemotron. Across the ten three-row grids containing $H$, Theorem~1 improves on monotonicity in nine and on the completion bound in six, tying each on the rest. All three certify 17 of 18 with six rows. For the remaining Gemma pair, moving 38 successes within one interval changes the winner while preserving every length and all six scores (Appendix~\ref{app:bi}).

\newpage
\section{RQ2\texorpdfstring{\enspace}{ }Do exact lengths suffice?}
\label{sec:sharp}

Our two Gemma constructions agree at 4K and 8K. At 6K, both average 5,118 tokens, yet one yields 67 correct answers and the other 29.

\emph{Theorem 2 (sharp bounds with lengths).}
In each interval $(\ell,r]$, lengths and stop flags identify $m$ natural finishes. Exact scores fix the number $s$ of successes. If $k$ of the $m$ finish by cap $c\in(\ell,r]$, the number correct among those $k$ lies in
\begin{equation}
\label{eq:sharp}
 [\max(0,s-(m-k)),\ \min(s,k)].
\end{equation}
Assigning successes to the earliest finishes attains every upper bound in Eq.~\eqref{eq:sharp} simultaneously. Assigning them to the latest attains every lower bound. Both preserve all reports and costs, so Eq.~\eqref{eq:gap} gives the exact extrema of $G(B)$.

For GPT-OSS Medium versus Low, lengths and stop flags lower the four-row ceiling from $+6.88$ to $-1.73$ points (Figure~\ref{fig:three}b). Medium loses under every compatible assignment. For Phi-4 Plus the same disclosure permits either winner. With the four scores, 9,600 lengths and all stop flags fixed, Plus trails Base by 3.14 points with late successes and leads by 1.16 with early ones (Figure~\ref{fig:three}c). Full replay gives $-1.37$ points (95\% CI $[-4.43,+1.20]$).

Reporting the two caps in the optimal replay mixture (21,048 and 25,030) alongside the four standard rows narrows the range to $[-1.37,-0.05]$ points, certifying a loss. We construct a sample matching all six rows, then withhold 25,030 and report 32K plus caps 1 through 21,139, the first cap over budget. Every affordable fixed cap loses. Yet reassigning successes only after 21,139 moves $G(B)$ from $-0.44$ to $+0.21$ points.

The missing 25,030-token cap exceeds the budget on its own. The optimal replay mixture uses it on just 2.44\% of requests, yet adding that single row to the 21,140 certifies the loss (Appendix~\ref{app:proof}).

\newpage
\section{RQ3\texorpdfstring{\enspace}{ }What must authors publish?}
\label{sec:release}

The frontier alone can hide fixed-cap differences. On P1, moving successes to later finishes leaves F's frontier intact while cutting its best fixed-cap score at M's budget from 45 to 27 out of 372 (Appendix~\ref{app:cross}).

In all nine Swift 1.5 temperature comparisons on GPQA Diamond and LiveCodeBench \citep{swift}, the hard-cap winner still scores higher at equal cost. On GPQA, temperature 0.75 ties the reference (1.0) at 486/594 with its best affordable fixed cap, yet leads by 0.39 points when mixing 12,100 and 33,944 at the same mean cost (Appendix~\ref{app:swift}).

\emph{Proposition 3 (exact reconstruction).}
Given $n$ attempts, the full curves $C$ and $A$ in Eq.~\eqref{eq:curves} are equivalent to the counts of attempts $n_j$ and successes $s_j$ at each length $j$. For $1\le b\le H$,
\begin{equation}
\label{eq:reconstruction}
\begin{aligned}
 C(b)-C(b-1)&=\Pr(L\ge b),\\
 A(b)-A(b-1)&=s_b/n.
\end{aligned}
\end{equation}
With $\Pr(L>H)=0$, successive tails differ by $n_b/n$. Summing the increments gives $C$ and $A$.

Report both counts by length (Table~\ref{tab:release}) and group by problem for paired intervals. From the two P1 files (6,081 bytes), Eq.~\eqref{eq:reconstruction} recovers both curves for each checkpoint. The frontiers cross at just one positive budget. F overtakes M only beyond 20,433 mean tokens, $1.87\times$ M's cost (Appendix~\ref{app:cross}, Figure~\ref{fig:cross}).

\section{Conclusion}
On the held-out exams, forced answering spends 4.64 million more tokens than loss masking at 32K. Even its best cap mixture needs 3.53 million extra tokens just to tie. We recommend reporting the minimum mean cost of matching the runner-up's score alongside the winning margin. With counts by length, readers can compare both models at their own budget, even if that budget never appeared in the original table.

\section*{Limitations}
For Qwen, we resample problems within exams with both checkpoints fixed. Our bounds assume fixed prompts and question-independent caps (Appendices~\ref{app:frontier} and~\ref{app:window}). We measure cost in generated tokens alone.

\bibliography{references}
\appendix
\section{Proofs and implementation}
\label{app:proof}

\noindent\emph{Theorem 1.}
Fix $0\le\ell<c\le r$ and write $S=\Pr(L>\ell)$ and $d=A(c)-A(\ell)$. By Eq.~\eqref{eq:survival}, $S\le U$ (also at the origin) and $0\le d\le q\le S$. The slack $\Delta$ combines the allowance $D(U-S)$ with the tokens saved by early stops, $\mathbb{E}[(r-L)\mathbf{1}_{\{\ell<L\le r\}}]$.

At most $U-d$ of all attempts continue past $c$, so
\begin{align*}
 C(c)-C(\ell)&\le(c-\ell)U,\\
 C(r)-C(c)&\le(r-c)(U-d).
\end{align*}
Adding gives $(r-c)d\le\Delta$. Set $x=C(c)-C(\ell)$. Multiplying the second inequality by $d$ gives
\begin{align*}
 d(DU-\Delta-x)&\le(r-c)d(U-d)\\
 &\le\Delta(U-d).
\end{align*}
Cancelling $-d\Delta$ yields $qx\ge dx\ge DU(d-\Delta/D)$.

For $d\le s$ the first point alone suffices, covering $q=s$ and thus $q=0$. For $d>s$ we have $s=\Delta/D$ and $q>0$. Put weight $(d-s)/(q-s)$ on the second point and the rest on the first. The mixture earns $A(\ell)+d$ at additional cost
\[
 \frac{d-s}{q-s}DU(1-s/q)=\frac{DU(d-s)}{q}\le x.
\]
Replacing each cap this way matches or improves any mixture at no extra cost.

\smallskip\noindent\emph{One GPT-OSS row, two winners.}
Our construction matches High's 32K score, mean cost and timeout count with 4,800 correct answers of length 3,200, 1,401 finishes at 32,099, 269 at 32,100 and 3,130 timeouts at 32,768. Of the 1,670 longer finishes, 1,043 are correct. At cap 3,200 this sample scores 50\%, beating Low by 2.64 points within Low's budget.

\begin{figure}[t]
\centering
\includegraphics[width=\linewidth]{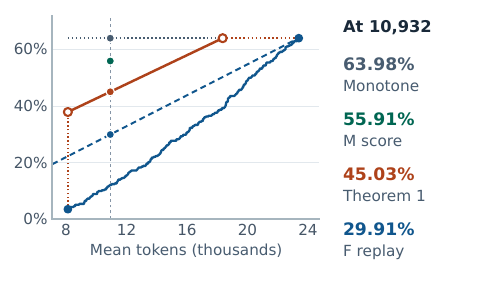}
\caption{At M's cost on Qwen P1, Theorem~1 lowers the ceiling from 63.98\% under monotonicity to 45.03\%. The line through the open circles bounds all 24,575 caps between 8K and 32K. F reaches 29.91\% by mixing caps (dashed blue). Solid blue shows fixed caps.}
\label{fig:chord}
\end{figure}

\smallskip\noindent\emph{The 8K row on P1.}
Monotonicity pairs $C(\ell)$ with $A(r)$. For 8K and 32K, Theorem~1 gives $(8{,}128,37.88\%)$ and $(18{,}363,63.98\%)$ after rounding. Putting 27.40\% on the latter and the rest on the former gives 45.03\%. Mixing the two reported caps with skips attains 29.90\%.

\smallskip\noindent\emph{Theorem 2.}
At level 3 of Table~\ref{tab:release}, at most $\min(k,s)$ successes fit among the first $k$ finishes. At most $m-k$ fit later, leaving at least $s-(m-k)$ among the first $k$. Placing successes at the earliest or latest finishes attains the respective bounds at every cap, with ties broken arbitrarily. All mixtures and their optima inherit these bounds because costs are unchanged.

\smallskip\noindent\emph{An eight-attempt example.}
A reference scores $5/8$ at mean cost 3. The challenger finishes four times at length 1, twice at 7 and twice at 19. The four shortest answers succeed, as do either both answers at 7 or both at 19. Both assignments agree through cap 6 and at 19. Cap 5 costs exactly 3, while caps 1, 7 and 19 cost 1, 4 and 7.

Mixing cap 1 with cap 7 (weight $2/3$ on 7) in the first case or cap 19 (weight $1/3$ on 19) in the second scores $2/3$ or $7/12$, giving gaps of $+1/24$ and $-1/24$. Each line dominates all caps, including zero, so both mixtures are optimal without skipping.

\smallskip\noindent\emph{Phi-4 beyond 16K.}
Base scores $5{,}473/9{,}600$ for 131,234,752 tokens. Place the last bin's 1,321 Plus successes last. Even with successes first in all earlier bins, the maximum gap is $-2.3042$ points (caps 15,173 and 32,377). Conversely, with the 1,321 successes first, even placing successes last in all earlier bins gives a minimum of $+0.9138$ points (caps 20,230 and 24,625).

Both pairs bracket Base's budget and define lines that bound all 32,769 scores from above. Their mixtures therefore attain these extrema. Whatever the assignment through 16K, changing the last bin alone can reverse the ranking with scores fixed at caps $1,\ldots,16{,}384$ and $32{,}768$.

\smallskip\noindent\emph{Six rows and 21,140 rows.}
We keep all 9,600 Plus lengths and stop flags. At 4K, 8K, 16K and 32K the success counts are 1,446, 2,963, 4,692 and 6,013. Full replay identifies the optimal caps $u=21{,}048$ and $v=25{,}030$. The recorded weight and score uniquely imply 5,333 and 5,674 successes (supplement). Adding $u$ or $v$ alone gives upper bounds of $+0.2223$ or $+0.8412$ points, respectively. Both together give $[-1.3718,-0.0510]$ by Theorem~2.

We construct the intervening scores from these six replay rows by placing successes first in each bin through $u$ and last thereafter. Caps 21,138 and 21,139 cost 13,670.148 and 13,670.528 tokens on average, bracketing Base's 13,670.287. The best affordable fixed cap scores 5,333 against Base's 5,473.

Reporting caps 1 through 21,139 and 32K leaves the timing of 680 later successes open. Assigning them last or first gives optimal gaps of $-0.4428$ (caps 19,615 and 32,377) and $+0.2120$ (19,589 and 26,513). Each pair straddles the budget and defines a line dominating all caps. Restoring $v$ alone narrows the sharp range to $[-0.3928,-0.0628]$. The optimal replay mixture uses $v$ on just 2.44\% of requests. On the rest it uses the cheaper cap $u$, bringing the mean cost down to Base's budget.

\smallskip\noindent\emph{Proposition 3.}
Write $T_b=C(b)-C(b-1)$ and $T_{H+1}=0$. Since $T_b$ is the fraction reaching token $b$, we have $n_b/n=T_b-T_{b+1}$ for \mbox{$1\le b\le H$} and $n_0/n=1-T_1$. Skips score zero, so $s_0=0$. Conversely, the counts give
\[
 C(b)=\sum_{j=0}^{H}\min(b,j)n_j/n,\quad
 A(b)=\sum_{j=1}^{b}s_j/n .
\]
Grouping the counts by problem also permits paired resampling.

\smallskip\noindent\emph{Data format.}
The LF-terminated CSV stores decimal integers in \texttt{tokens}, \texttt{attempts} and \texttt{correct}. Omitting empty lengths gives 2,543 bytes for F and 3,538 for M on P1.

\smallskip\noindent\emph{Related optimization problems.}
Reward rates for controlled restarts \citep{cayci} and bounds on utility from capped runtimes \citep{graham} account for the cost of waiting. Shape restrictions also bound unobserved points in optimization \citep{bertsimas}. Here every correct answer must finish. This links the two reported columns, since each early success limits subsequent growth in mean cost.

\section{Qwen evaluation records}

The \href{https://huggingface.co/collections/JetBrains-Research/budget-internalization}{step-300 checkpoints} for F and M are civilsnake and deeplocust at 8K, gamegnat and selectasp at 4K. P0 and P2 share four exams (Appendix~\ref{app:external}). We take two draws per problem on P0 and four on P1 and P2, reusing M records on P2 where prompt hashes and seeds match. We request steps and a separate final answer. We use a 32,768-token cap, temperature 1, top-$p$ 0.95, top-$k$ 20, presence penalty 1.5 and repetition penalty 1. For zero-based problem $i$ and draw $s$, the seed is $20261207+4i+s$.

\smallskip\noindent\emph{Held-out exams.}
We fixed the replay test before P1 and derived the sparse bounds from its reports. P1 includes all 93 problems across three exams, 30 from \href{https://huggingface.co/datasets/MathArena/aime_2026}{AIME 2026}, 30 from \href{https://huggingface.co/datasets/MathArena/hmmt_nov_2025}{HMMT November 2025} and 33 from \href{https://huggingface.co/datasets/MathArena/hmmt_feb_2026}{HMMT February 2026}. Normalized statements had no exact matches in P0 or the 40,315 \href{https://huggingface.co/datasets/agentica-org/DeepScaleR-Preview-Dataset}{DeepScaleR} training records. One near-match differed in iteration count. Both prespecified checks preserve the reversal. Omitting AIME 2026 item 7 gives gaps of $+8.15$ points at 32K and $-25.64$ at equal cost. Omitting the three proof tasks gives $+8.33$ and $-26.08$. The respective tie cost ratios are 1.86 and 1.85.

\smallskip\noindent\emph{Grading.}
We grade final answers, even for proof tasks. For AIME we extract an integer from the last five lines after reasoning. For HMMT and BRUMO, \href{https://github.com/huggingface/Math-Verify}{Math-Verify} checks an explicit answer line, a boxed expression or the final line. In natural replay, extraction failures and timeouts score zero.

\section{Paired estimates}
\label{app:paired}

We resample problems within exams 9,999 times (seed 20261212), keeping all draws, budgets and checkpoints paired. Each replicate refits M's cost and score and F's optimum. Pointwise 95\% percentile intervals retain infinite tie costs when F cannot reach M's score (13, nine and zero replicates on P0--P2). Two-sided fixed-cap tests enumerate sign flips of paired problem differences.

\captionsetup[table]{skip=5pt}
\begin{table*}[t]
\centering\small
\renewcommand{\arraystretch}{0.94}
\setlength{\aboverulesep}{1pt}
\setlength{\belowrulesep}{1.4pt}
\setlength{\tabcolsep}{4.1pt}
\begin{tabular}{@{}lrrrrr@{}}
\toprule
Panel & F $-$ M at 16K & F $-$ M at 32K & Change to equal cost & W / T / L & 32K $p$ \\
\midrule
P0 & \ensuremath{-}18.33 [\ensuremath{-}25.00, \ensuremath{-}12.08] & +10.42 [4.17, 17.08] & \ensuremath{-}36.01 [\ensuremath{-}39.81, \ensuremath{-}31.56] & 28 / 82 / 10 & 0.00360 \\
P1 & \ensuremath{-}26.88 [\ensuremath{-}34.41, \ensuremath{-}19.62] & +8.06 [3.23, 13.17] & \ensuremath{-}34.06 [\ensuremath{-}38.28, \ensuremath{-}29.74] & 32 / 49 / 12 & 0.00641 \\
P2 & \ensuremath{-}0.21 [\ensuremath{-}4.58, 4.17] & +11.67 [7.50, 15.83] & \ensuremath{-}28.04 [\ensuremath{-}31.61, \ensuremath{-}24.36] & 50 / 60 / 10 & \ensuremath{<}0.000001 \\
\bottomrule
\end{tabular}
\caption{Qwen accuracy gaps (F minus M) in percentage points with paired 95\% intervals. Column four gives the matched gap minus the 32K gap within each bootstrap replicate. Wins, ties and losses compare F and M on each problem's mean score at 32K. The last column tests the 32K gap.}
\label{tab:paired}
\end{table*}

On P2, F trails M by one correct answer at the prespecified 16K cap (Table~\ref{tab:paired}). At 8K, a supplementary check gives 49 versus 195 correct out of 480 ($-30.42$ points $[-36.25,-24.38]$).

\begin{figure*}[t]
\captionsetup{skip=5pt}
\centering
\includegraphics[width=\textwidth]{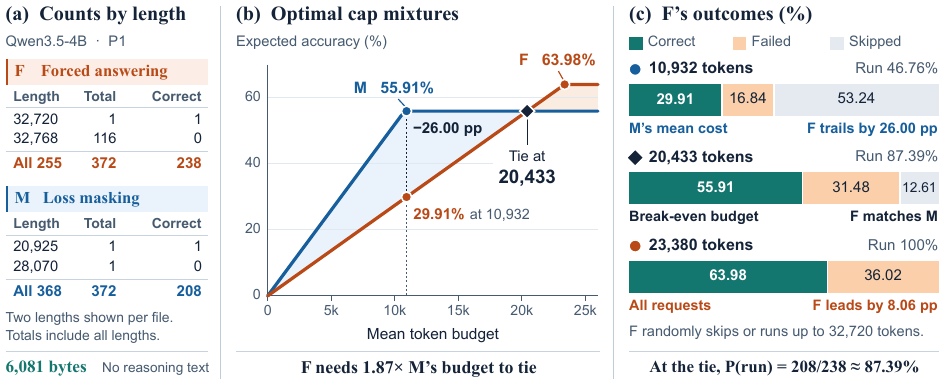}
\caption{(a) Counts by length on P1. (b) F needs $1.87\times$ M's budget to tie. (c) F gets 238 answers right with a 32,720-token cap. Running F with probability $208/238$ matches M's 208 correct answers in expectation.}
\label{fig:cross}
\end{figure*}

\section{Computing the frontier}
\label{app:frontier}

Starting from zero, we scan correct finish lengths in order, discarding dominated points and dropping the middle of any last three points with nondecreasing slopes. Linear programs over all 32,769 caps verify Qwen optima and tie costs. We find every crossing by merging vertex costs, between which the gap is linear.

F's positive frontier vertices occur at caps 28,271 and 32,713 on P0, 32,720 on P1 and 27,908 on P2. Applying P0's optimum unchanged to P1 (28,271 with probability 50.37\%, otherwise skip) yields 28.57\% accuracy, $-27.34$ points relative to M $[-32.69,-22.01]$. Its mean cost exceeds M's by 32.68 tokens $[-492.85,523.44]$.

\smallskip\noindent\emph{Routing by exam.}
On P0, we weight each exam's frontier segments by exam size and allocate tokens in descending order of marginal accuracy gain per token. Routing raises F from 32.32\% to 38.10\% at the cost where M scores 57.92\%.

\smallskip\noindent\emph{Masking the final answer.}
The \mbox{unitedtrout} checkpoint scores the forced answer but excludes its tokens from the training loss. With one cap distribution across exams, M leads this variant by 25.07 points [18.00, 31.33] at equal cost.

\section{One crossover across all mean budgets}
\label{app:cross}

Let $e_F=\max_{b:C(b)>0} A(b)/C(b)$. Every mixture scores at most $e_F x$ at budget $x$. Mixing the maximizing cap with skips attains this bound up to that cap's cost. On all three panels its accuracy exceeds M's maximum $a$, so F first ties M at $T=a/e_F>B$.

For $0<x\le B$, mixing 32K with skips gives M a score of $ax/B>e_F x$. For $B<x<T$, M scores $a>e_F x$. For $x>T$, F beats $a$ by running its maximizing cap $b^*$ with probability $\min(1,x/C(b^*))$ (Figure~\ref{fig:cross}).

The crossings on P0--P2 occur at 18,334, 20,433 and 12,466 tokens, or 1.79 [1.55, 2.03], 1.87 [1.66, 2.08] and 1.43 [1.29, 1.56] times M's cost. On P1, F and M earn 27.35 and 51.15 correct answers per million tokens at 32K. Optimizing F's cap improves its rate by 0.064\%.

\smallskip\noindent\emph{One frontier, 19 fixed-cap scores.}
On P1 all 45 finishes by 11,225, the largest cap affordable at M's budget, are correct. All 18 incorrect finishes lie between 11,225 and 32,720. Swapping $k$ errors with $k$ of the 32 successes in $(8{,}192,11{,}225]$ preserves costs and the scores at 4K, 8K, 32K and both frontier vertices (skip and 32,720). Intermediate scores can only fall.

The best affordable fixed cap earns $45-k$ successes. Since only 18 natural finishes can be errors, this exhausts the range given the lengths, stop flags, 32K score and frontier.

\smallskip\noindent\emph{One more token.}
If every F timeout (116 on P1) succeeded one token later, mean cost and accuracy would each rise by the timeout fraction. With this option, F needs 1.28, 1.26 and 1.43 times M's cost to tie on P0--P2.

\section{Reserved answer windows}
\label{app:window}

We separate reasoning from answering \citep{qi2025optimizing,xu2025scalable} and reserve the 120-token window used in \href{https://huggingface.co/JetBrains-Research/budget-internalization-qwen3.5-4b-8k-grpo-forced-answer-civilsnake-s300#training}{F's training}. Let $U_i(c)$ indicate that attempt $i$ is unfinished at $c$. We choose the largest $c\le32{,}648$ for which M's budget covers the full window on every unfinished attempt,
\[
  n^{-1}\sum_i[\min(L_i,c)+120U_i(c)]\le B.
\]
For each unfinished attempt we close the thinking segment, start a boxed answer and offset the seeds by $4n_{\rm problems}$. We grade the new answer alone, accepting parseable timeouts. Bootstrap replicates keep $c$ fixed and refit costs, scores and mixture weights.

On P1, prompting at $c=11{,}104$ recovers 78 answers for 121/372 overall, a gain of 20.97 points [15.86, 26.34] at a mean cost of 10,900. With this option in the mixture, M leads by 23.31 points [16.83, 29.85] and F ties at 20,180 tokens (ratio 1.85 [1.63, 2.07]). Of 329 prompted answers, 236 parse and 102 finish naturally. Requiring a natural stop gives 86/372 correct. The answers use 27,929 output tokens in total, plus nine input tokens per prompt.

On P0, prompting at $c=10{,}596$ recovers 49/201 for 88/240 overall (36.67\%, mean 10,201). Requiring a natural stop gives 28.75\%. Including the 8,192 prompt option as well yields 36.75\% and a tie cost of 17,936. P2 uses ordinary decoding.

\section{External replay checks}
\label{app:external}

Scorio Trace \citep{scorio,scoriotrace}, revision \texttt{176c59089b23}, covers AIME 2024 and 2025, BRUMO 2025 and HMMT February 2025. Each of five settings has 80 draws per problem (30 problems per exam, seeds 1234--1313, temperature 0.6, top-$p$ 0.95). We fixed the four comparisons and cap grids before inspecting individual records. After pairing draws by problem and seed, we verified that answer keys and instruction status matched and computed bounds before full replay.

\begin{table}[t]
\centering\small
\renewcommand{\arraystretch}{0.94}
\setlength{\aboverulesep}{1pt}
\setlength{\belowrulesep}{1.4pt}
\begin{tabular*}{\columnwidth}{@{\extracolsep{\fill}}lrr@{}}
\toprule
Pair & 32K gap & Shift \\
\midrule
H$-$L & $[10.23,16.90]$ & $[-44.95,-31.88]$ \\
H$-$M & $[-5.39,0.02]$ & $[-21.25,-11.56]$ \\
M$-$L & $[13.24,19.11]$ & $[-28.12,-15.31]$ \\
P$^+-$P & $[3.75,7.55]$ & $[-9.93,-4.79]$ \\
\bottomrule
\end{tabular*}
\caption{Paired 95\% intervals in percentage points. Shift is the matched gap minus the 32K gap. H, M and L denote GPT-OSS-20B High, Medium and Low. P and P$^+$ denote Phi-4-reasoning Base and Plus.}
\label{tab:ext-shifts}
\end{table}

\smallskip\noindent\emph{Paired estimates.}
The 95\% intervals favor High at 32K and Low at equal cost (Tables~\ref{tab:main} and~\ref{tab:ext-shifts}). We resample problems within exams 9,999 times, keeping draws paired and refitting the budget and mixture. Under within-problem exchangeability, 1,999 two-sided permutations with a plus-one correction and Holm adjustment across pairs per metric give matched $p$-values of 0.002, 0.002, 0.030 and 0.2085 in Table~\ref{tab:ext-shifts} order.

\begin{table}[t]
\centering\small
\renewcommand{\arraystretch}{0.94}
\setlength{\aboverulesep}{1pt}
\setlength{\belowrulesep}{1.4pt}
\setlength{\tabcolsep}{1pt}
\begin{tabular*}{\columnwidth}{@{\extracolsep{\fill}}lrr@{}}
\toprule
H$-$L & 32K [95\% CI] & Matched [95\% CI] \\
\midrule
AIME '24 & $6.63\,[3.63,10.00]$ & $-10.48\,[-23.99,-3.61]$ \\
AIME '25 & $8.17\,[3.92,12.71]$ & $-9.41\,[-18.03,-2.91]$ \\
BRUMO & $19.67\,[10.25,28.08]$ & $-37.08\,[-48.68,-24.74]$ \\
HMMT & $19.54\,[11.41,28.42]$ & $-17.14\,[-25.83,-8.41]$ \\
\midrule
\end{tabular*}
\par\noindent
\begin{tabular*}{\columnwidth}{@{\extracolsep{\fill}}lrrr@{}}
Exam & H$-$M & M$-$L & P$^+-$P \\
\midrule
AIME '24 & $-1.29{\to}{-7.23}$ & $7.92{\to}{1.84}$ & $4.67{\to}{-2.08}$ \\
AIME '25 & $-0.96{\to}{-7.62}$ & $9.13{\to}{1.21}$ & $8.46{\to}{1.33}$ \\
BRUMO & $-4.08{\to}{-35.23}$ & $23.75{\to}{-22.47}$ & $3.00{\to}{-4.51}$ \\
HMMT & $-4.42{\to}{-23.28}$ & $23.96{\to}{-10.82}$ & $6.38{\to}{-0.21}$ \\
\bottomrule
\end{tabular*}
\caption{High's lead reverses on each exam. Arrows give gaps at 32K and at equal cost in points, with cap mixtures optimized per exam.}
\label{tab:ext-exams}
\end{table}

\smallskip\noindent\emph{Exam-level estimates.}
On each exam, the pointwise 95\% intervals favor High at 32K and Low at equal cost (2,999 paired bootstrap replicates per exam, Table~\ref{tab:ext-exams}).

On AIME 2024 and 2025, three rows (8K, 16K and 32K) certify that Medium beats Low by at least 0.31 and 0.69 points on these records. The paired replay intervals across problems are $[-6.96,5.33]$ and $[-3.21,5.45]$.

\begin{table}[t]
\centering\small
\renewcommand{\arraystretch}{0.94}
\setlength{\aboverulesep}{1pt}
\setlength{\belowrulesep}{1.4pt}
\setlength{\tabcolsep}{2pt}
\begin{tabular*}{\linewidth}{@{\extracolsep{\fill}}lrrr@{}}
\toprule
Caps kept & Monotone & Finish & Thm. 1 \\
\midrule
Only $H$ & 0 & 0 & 0 \\
$H/4,H$ & 2 & 7 & 8 \\
Largest three & 6 & 8 & 13 \\
Largest four & 16 & 16 & 17 \\
All six & 17 & 17 & 17 \\
\bottomrule
\end{tabular*}
\caption{With the three largest caps, Theorem~1 certifies 13 of 18 reversals in \emph{Budget Internalization}, up from 8 using the completion constraint (Finish). $H$ is each family's largest cap (Appendix~\ref{app:bi}).}
\label{tab:bi}
\end{table}

\begin{table*}[t]
\centering\small
\renewcommand{\arraystretch}{0.92}
\setlength{\aboverulesep}{1pt}
\setlength{\belowrulesep}{1.4pt}
\setlength{\tabcolsep}{3pt}
\begin{tabular*}{\textwidth}{@{\extracolsep{\fill}}lrrrrrrrrr@{}}
\toprule
& \multicolumn{2}{c}{Temperature} & & \multicolumn{2}{c}{Mean tokens} & \multicolumn{3}{c}{Gap (points)} & \\
\cmidrule(lr){2-3}\cmidrule(lr){5-6}\cmidrule(lr){7-9}
Task & Leader & Rival & Pairs & Leader & Rival & Full cap & Fixed & Mixture & Paired 95\% CI \\
\midrule
GPQA & 1 & 0 & 198 & 3,790 & 4,085 & $+2.02$ & $+2.02$ & $+2.02$ & $[-2.02,+6.06]$ \\
GPQA & 1 & 0.25 & 594 & 3,791 & 3,969 & $+0.17$ & $+0.17$ & $+0.17$ & $[-2.02,+2.36]$ \\
GPQA & 0.5 & 1 & 594 & 3,988 & 3,791 & $+1.35$ & $+0.17$ & $+0.49$ & $[-2.31,+3.37]$ \\
GPQA & 0.75 & 1 & 594 & 3,980 & 3,791 & $+1.18$ & $+0.00$ & $+0.39$ & $[-2.70,+3.20]$ \\
\addlinespace[2.4pt]
LCB & 1 & 0 & 100 & 38,466 & 45,533 & $+15.00$ & $+15.00$ & $+15.00$ & $[+7.00,+23.00]$ \\
LCB & 1 & 0.25 & 300 & 37,191 & 42,218 & $+6.67$ & $+6.67$ & $+6.67$ & $[+1.67,+11.67]$ \\
LCB & 1 & 0.5 & 292 & 36,638 & 39,866 & $+4.11$ & $+4.11$ & $+4.11$ & $[+0.34,+8.11]$ \\
LCB & 1 & 0.75 & 300 & 37,191 & 38,854 & $+3.00$ & $+3.00$ & $+3.00$ & $[-1.67,+7.67]$ \\
LCB & 1 & 0.9 & 300 & 37,191 & 38,591 & $+3.00$ & $+3.00$ & $+3.00$ & $[-1.67,+7.33]$ \\
\bottomrule
\end{tabular*}
\caption{In all nine Swift 1.5 comparisons, the winner at 100,000 tokens retains its lead at matched cost. Intervals use fixed pair order. On GPQA at 0.75, mixing turns a tie into a 0.39-point lead. LCB is LiveCodeBench v6 hard-100.}
\label{tab:swift}
\end{table*}

\smallskip\noindent\emph{Exam mix and prompts.}
We retain the original developer prompts and labels. Excluding HMMT for disputed grades \citep{zhang2026budget} gives High--Low gaps of $+11.49$ points at 32K and $-22.62$ $[-30.17,-15.37]$ at equal cost. On the same 60 AIME problems, the High--Low gap changes from $+3.65$ to $-2.30$ $[-6.41,0.72]$ for the 64 draws per problem with an answer instruction, and from $+22.40$ to $-33.72$ $[-41.39,-25.37]$ for the 16 with different seeds and no instruction.

\smallskip\noindent\emph{Output limits and scoring.}
We credit correct answers that stop naturally by the cap. GPT-OSS timeouts use 32,768 output tokens. The 4,116 Phi timeouts reach that limit including the prompt, leaving 31,728--32,506 output tokens. At a common output cap of 31,728, cost matching moves the Plus--Base gap from $+5.51$ to $-1.62$ and High--Low from $+12.95$ to $-25.23$.

Crediting the 300 High and nine Medium timeouts labeled correct at their recorded lengths changes the High--Medium gap at 32K from $-2.69$ to $+0.34$ points. At equal cost it is $-18.93$. Under this rule High--Low goes from $+16.60$ to $-25.16$.

\section{Auditing a published table}
\label{app:bi}

We pair each base model in Table~8 of \citet{zavidnyi2026budget} with six step-300 GRPO checkpoints in their Table~16 (seeds 42--44, 60 AIME problems, three draws each). Qwen trains at 4K and 8K with six evaluation caps doubling from 2K to 64K. Gemma4-E2B and Nemotron-3-Nano-4B train at 1K and 2K with caps from 512 to 16K. At the trained model's mean cost, base leads of 11.11--30.55 points at $H$ become gaps of $-39.66$ to $-5.78$ points using reported caps and skips. We bound omitted caps allowing $\pm5$ tokens and $\pm0.005$ points per cell in the base model's favor.

We assume the base rows (their Appendix~D) use the trained models' common-prefix replay (Appendix~I). Under independent sampling from a cap-blind decoder, the constraints apply to population curves.

\smallskip\noindent\emph{Removing rows.}
We vary the available base rows at a fixed trained target (Table~\ref{tab:bi}). On $(\ell,r]$, monotonicity permits $A(r)$ at $C(\ell)$. Requiring successes to finish also gives $A(c)\le 1-[C(r)-C(c)]/(r-\ell)$. We optimize each bound with skips.

For Theorem~1 we bound both terms in $U$ from above to obtain $\bar U$. With bars denoting cell extremes, $\bar s=\bar U-(\underline C_r-\overline C_\ell)/(r-\ell)$ bounds $\Delta/D$. The first point gives $\min(\overline A_r,\overline A_\ell+\bar s)$ at cost $\underline C_\ell$. For score $\overline A_r$, add cost $D\bar U\max(0,1-\bar s/\underline q)$ with $\underline q=\max(0,\underline A_r-\overline A_\ell)$, adding zero if $\underline q=0$.

With the three largest caps, monotonicity, completion and Theorem~1 certify 5/6/6 reversals for Qwen, 1/1/3 for Gemma and 0/1/4 for Nemotron. Nemotron (1K, seed 43) gives gap ceilings of $+9.49$, $+7.15$ and $-0.52$ points. Across ten three-row grids containing $H$, the totals are 45, 74 and 93 for the same 18 pairs. All three methods certify 17 with six rows.

\smallskip\noindent\emph{Two winners for Gemma.}
Gemma (2K, seed 43) scores 17.78\% at 2,000 mean tokens. Two samples of 180 match all six base rows with lengths (counts) 268 (5), 2,047 (2), 3,250 (27), 4,352 (38), 5,708 (2), 7,936 (38), 8,964 (61) and 16,383 (7). Both samples credit all finishes at 2,047, 3,250 and 16,383. Placing the other 38 successes at 4,352 or 7,936 preserves the 4K and 8K scores. In each case that cap maximizes accuracy per token. Mixing it with skips yields 18.39\% or 12.06\%, bracketing 17.78\%.

\section{Science and code replay}
\label{app:swift}

We replay nine temperature comparisons from \citet{swift}, revision \texttt{fc19d1e} (Table~\ref{tab:swift}). We pair temperature 1.0 with each alternative by problem and seed across 198 GPQA and 100 LiveCodeBench problems (seed 0 for greedy, 0--2 otherwise). Eight missing code requests at 0.5 leave 292 pairs. Timeouts score zero. We resample questions 9,999 times (seed 1729), keeping draws paired and refitting budgets and mixtures. The leader spends less on all five code and two science comparisons.

On GPQA, temperatures 0.5 and 0.75 score 494 and 493 versus 486 out of 594. At 3,791 tokens, the best fixed caps retain 487 and 486 successes. Mixing 12,500 and 100,000 gives leads of 0.27 and 0.35 points. Optimizing over all caps yields $+0.49$ $[-2.31,3.37]$ and $+0.39$ $[-2.70,3.20]$. At 0.75, the optimal mixture uses 33,944 about 64\% of the time and 12,100 otherwise.

\end{document}